\documentclass[letterpaper]{article}
\usepackage{aaai2027}
\usepackage[hyphens]{url}
\usepackage{graphicx}
\usepackage{natbib}
\usepackage{caption}
\usepackage{amsmath}
\usepackage{multirow}
\usepackage{threeparttable}
\usepackage{makecell}
\title{Efficient Generative Video Compression with Causal Latent Modeling}
\author{
    Chuqin Zhou\textsuperscript{\rm 1},
    Xiaoyue Ling\textsuperscript{\rm 1},
    Yunuo Chen\textsuperscript{\rm 1},
    Yongqi Zhai\textsuperscript{\rm 2},
    Jing Wang\textsuperscript{\rm 3},
    Guo Lu\textsuperscript{\rm 1}\corresponding
}
\affiliations{
    \textsuperscript{\rm 1}Shanghai Jiao Tong University\\
    \textsuperscript{\rm 2}Pengcheng Laboratory\\
    \textsuperscript{\rm 3}Institute of Media Technology and Experience Design, Huawei\\
    \{zhouchuqin, xiaoyue\_ling, cyril-chenyn, luguo2014\}@sjtu.edu.cn, zhaiyq@pcl.ac.cn, wangjing215@huawei.com
}
\begin{document}

\maketitle

\begin{abstract}
Generative video codecs can synthesize realistic textures at ultra-low bitrates where conventional codecs exhibit severe perceptual degradation. However, the pursuit of increasingly powerful generative priors has resulted in systems that are computationally expensive, temporally unstable, and challenging to train and deploy. We present CGVC, a \textit{C}ausal \textit{G}enerative \textit{V}ideo \textit{C}ompression framework designed for practical efficiency. We observe that tokenizer design plays a more important role in reconstruction quality than is commonly recognized. Motivated by this observation, CGVC is built upon an efficient causal video tokenizer with an enlarged information bottleneck. Temporal continuity across sequentially processed groups is maintained through causal latent coding, which propagates temporal context using a lightweight cache mechanism. In addition, a unified coding framework handles both I- and P-groups within a single model, substantially simplifying the overall system design. On UVG, CGVC achieves a 91.8\% DISTS BD-Rate reduction over DCVC-RT and decodes 720p videos at 39.2 FPS (5.9$\times$ faster than GLC-Video) on a consumer GPU with 79.8\% fewer computations. 
\end{abstract}

\section{Introduction}

Video has become one of the most bandwidth-intensive forms of digital communication and continues to drive the demand for efficient compression. While modern coding standards~\cite{Sullivan_2012_TCSVT_HEVC, Bross_2021_TCSVT_VVC} and neural video codecs (NVCs)~\cite{Chen_25_ICCV_HyTIP, Liao_25_MM_EHVC} can deliver acceptable fidelity at moderate bitrates, their reconstructions often degrade sharply under ultra-low bandwidth constraints, exhibiting blocking artifacts, over-smoothed textures, and temporal distortions. Ultra-low bitrate operation is increasingly important for bandwidth-constrained applications such as mobile video communication, satellite transmission, and edge-device streaming. Under these conditions, minimizing pixel-level distortion alone is insufficient; perceptual quality and fine texture preservation must be prioritized~\cite{Blau_2019_ICML_Rethinking, Li_25_ISCAS_DVMAF}.

This challenge has motivated the integration of generative models into the compression pipeline. Early approaches incorporate generative adversarial networks~\cite{Goodfellow_2014_NeurIPS_GAN} to improve visual quality through adversarial supervision~\cite{Yang_22_IJCAI_PLVC, Li_23_MM_HVFVC}, yet remain constrained by the underlying coding paradigm and achieve limited gains at ultra-low bitrates. Subsequent tokenizer-based methods~\cite{Shukor_22_MM_SGANC, Qi_25_TCSVT_GLCVideo, Zheng_26_CVPR_GVC1D} introduce pretrained generative models to construct compact latent representations, offering stronger generative priors but at the cost of increased model complexity. More recently, diffusion-based approaches~\cite{Ma_25_VCIP_DiffVCOSD, Mao_26_CVPR_GNVC-VD, Zhou_25_AAAI_controllable} employ powerful diffusion decoders to further enhance perceptual quality. Overall, these methods increasingly rely on heavy decoder-side generative priors.

\begin{figure}[t]
    \centering
    \includegraphics[width=1\linewidth]{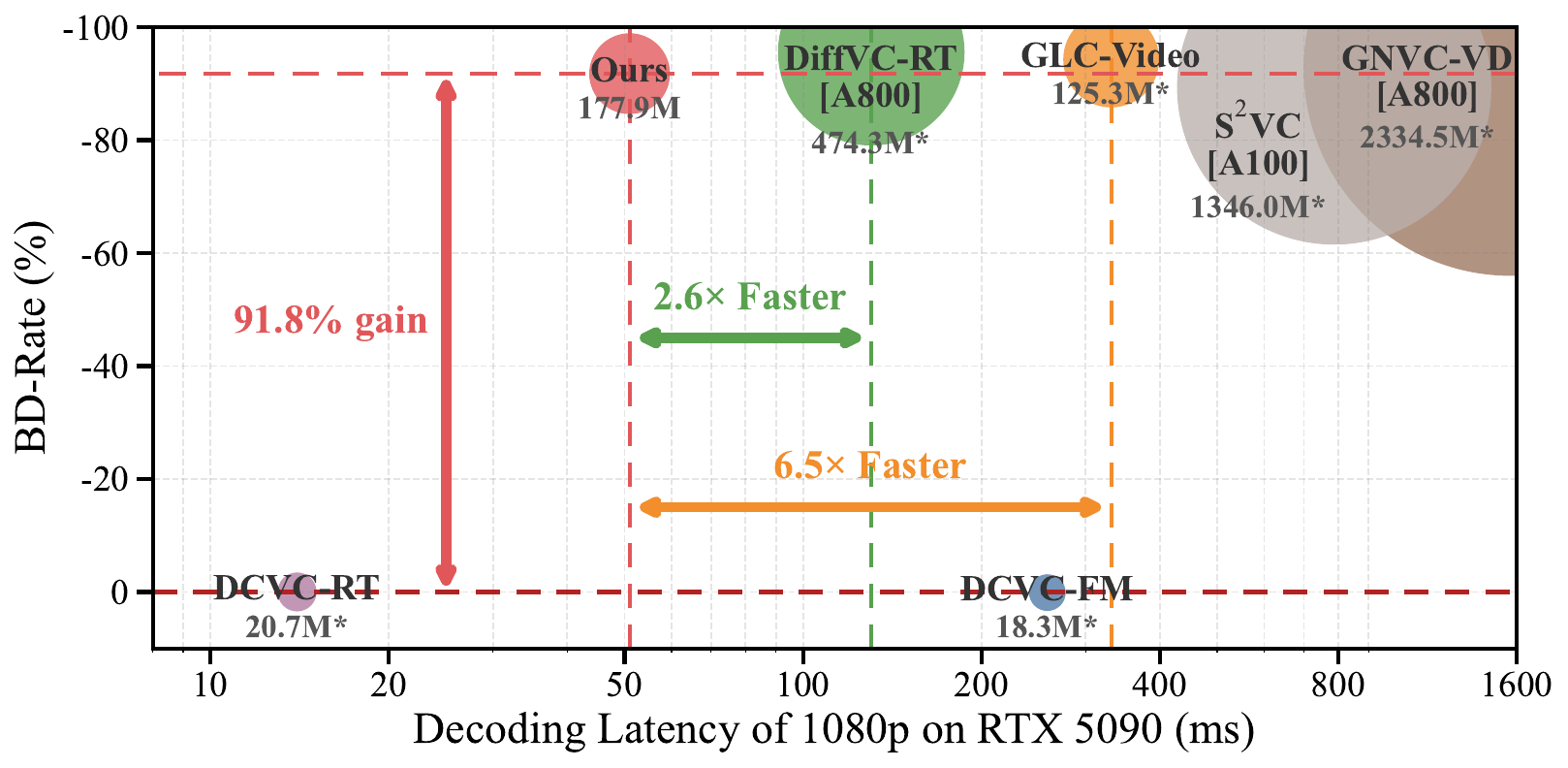}
    \caption{
        Rate-perception performance (DISTS-BD-Rate on UVG dataset) versus 1080p decoding latency, where literature-reported timings are plotted alongside our RTX 5090 measurements. Circle size indicates model parameters, showing the P-frame model size for separate I/P methods (marked with *; total I+P parameters are listed in Table~\ref{speed}). CGVC achieves a 91.8\% BD-Rate gain over DCVC-RT while being 6.5$\times$ faster than GLC-Video at 1080p.
    }
    \label{fig:first}
\end{figure}

However, the increasing reliance on stronger generative priors has also resulted in systems with substantial complexity. Heavyweight generative decoders incur significant computational overhead, and most methods~\cite{Ma_25_tomm_DiffVC, Zhou_25_VI_tvc} require thousands of kMACs/pixel while decoding far below real time even on high-end GPUs. Moreover, generative models are highly sensitive to latent perturbations. Small quantization differences between consecutive frames can lead to noticeable temporal flickering~\cite{Xue_26_CVPR_S2VC, Ma_26_arxiv_DiffVC-RT}, whereas existing frameworks provide only limited support for preserving temporal consistency across sequentially coded groups. In addition, most approaches rely on separate I-frame and P-frame models trained through multi-stage optimization pipelines, which increases both parameter count and deployment complexity. As illustrated in Figure~\ref{fig:first}, existing generative codecs predominantly occupy the high-latency and high-parameter regime, leaving a considerable gap between state-of-the-art perceptual performance and practical deployment requirements.

Motivated by this, we revisit the tokenizer that maps video frames into the latent space for compression and reconstruction, finding that tokenizer design strongly governs how much visual information is preserved before generative reconstruction. These findings indicate that improving the tokenizer backbone complements scaling generative priors, offering a promising path toward efficient generative video compression with substantially lower complexity.

Based on this insight, we propose CGVC, a \textit{C}ausal \textit{G}enerative \textit{V}ideo \textit{C}ompression framework designed for practical efficiency. We adopt an efficient causal video tokenizer with an expanded information bottleneck to preserve richer latents, introduce causal latent coding with a lightweight cache to propagate cross-group temporal context, and develop a unified group coding framework for I- and P-groups within a single model, eliminating separate models and multi-stage training. Our main contributions are:
\begin{itemize}
\item We identify the latent bottleneck of tokenizer as an important limitation on reconstruction capacity in generative video compression, and address it by adopting an efficient causal video tokenizer with an expanded bottleneck.
\item We introduce causal latent coding that combines causal temporal modeling with a cache padding mechanism, enabling explicit cross-group temporal context propagation under low-latency sequential processing.
\item We develop a unified group coding framework that jointly processes I- and P-groups within a single model, substantially reducing training complexity, parameter redundancy, and deployment overhead.
\end{itemize}

\section{Related Work}

\subsubsection{Distortion-oriented Video Compression.}
The objective of distortion-oriented compression is to minimize bitrate by eliminating redundancy while preserving pixel-level fidelity. Existing methods can be broadly categorized into traditional and learning-based codecs. Traditional codecs~\cite{Sullivan_2012_TCSVT_HEVC, Bross_2021_TCSVT_VVC} typically follow a hybrid coding paradigm, removing spatial and temporal redundancy through intra- and inter-frame prediction. Learning-based codecs~\cite{Hu_2021_CVPR_FVC, Li_24_CVPR_DCVCFM, Du_26_TCSVT_LLMLossless} have surpassed traditional approaches in compression performance. Inspired by the hybrid framework, DVC~\cite{Lu_2019_CVPR_DVC} presents the first end-to-end optimized video compression model, replacing key components of H.264/H.265 with neural networks. DCVC~\cite{Li_21_NeurIPS_DCVC} further improves redundancy removal by replacing explicit residual coding with conditional coding, while DCVC-RT~\cite{Jia_25_CVPR_DCVCRT} employs implicit temporal modeling to eliminate complex motion modules and achieves real-time performance. VCT~\cite{Mentzer_2022_NeurIPS_VCT} instead models temporal latent distributions directly with a transformer over previously reconstructed latents. Despite these advances, existing NVC methods remain fundamentally constrained by the rate-distortion optimization objective, which proves insufficient at ultra-low bitrates where blocking artifacts and over-smoothed textures become visually prominent. This limitation motivates incorporating perceptual objectives and generative models into the compression framework.

\begin{figure*}[t]
    \centering
    \includegraphics[width=1\linewidth]{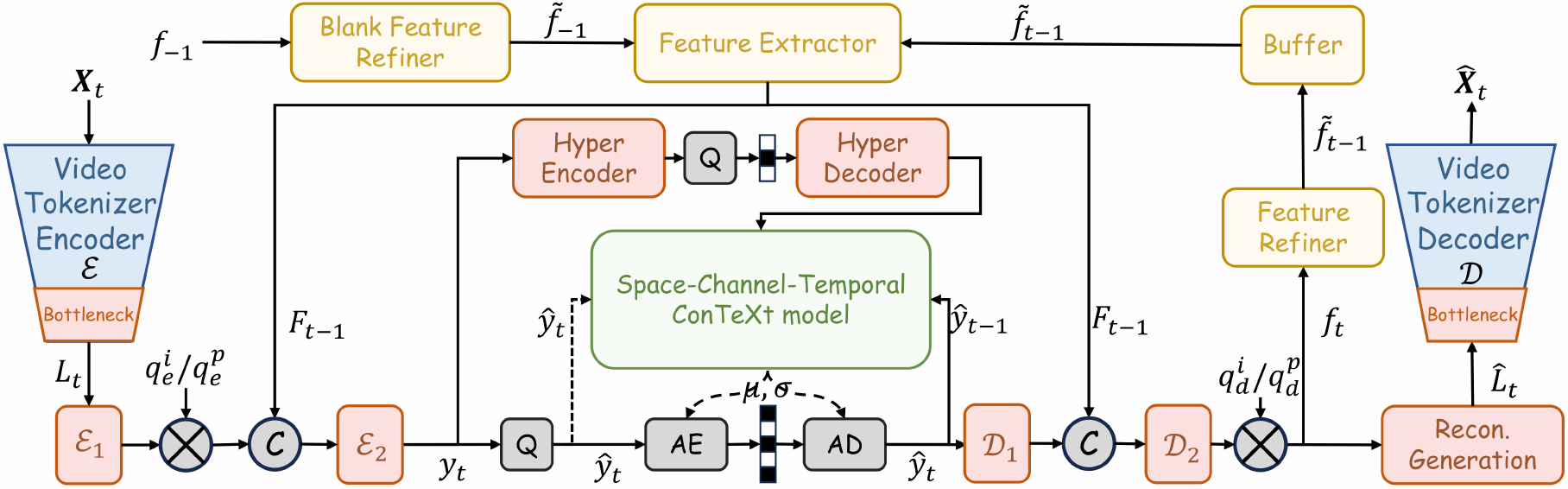}
    \caption{
    Overview of the proposed CGVC framework. Input video group $\mathbf{X}_t$ is encoded into latent representation $y_t$ via the causal video tokenizer encoder $\mathcal{E}$, where all intermediate transform modules are built upon causal 3D convolutions to ensure temporal continuity with minimal latency. To enable unified processing of both group types, a learnable $f_{-1}$ provides a surrogate temporal reference for I-groups, while P-groups utilize previously reconstructed features $\tilde{f}_{t-1}$ from the buffer. 
    }
    \label{architecture}
\end{figure*}

\subsubsection{Perception-oriented Video Compression.}
Current methods encompass GAN-based~\cite{Mentzer_22_ECCV_NVCGAN, Zhu_22_PCS_STFT}, tokenizer-based~\cite{Zhou_25_VI_tvc}, and diffusion-based approaches~\cite{Ling_26_TBC_FreeGVC, Chen_26_ECCV_NeFIC, Zhou_26_TCSVT_DualRep}. GAN-based methods~\cite{Yang_22_IJCAI_PLVC, Li_23_MM_HVFVC, Du_24_JETCAS_Cgvc-t} enhance perceptual quality through temporal discriminators or perceptual losses, yet remain effective mainly at higher bitrates (e.g., $>$0.03 bpp) where perceptual degradation is less pronounced. Tokenizer-based methods~\cite{Shukor_22_MM_SGANC, Qi_25_TCSVT_GLCVideo} introduce generative priors, yet remain constrained by the representational capacity of the tokenizer, limiting reconstruction fidelity and temporal continuity. Diffusion-based methods either~\cite{Wan_25_ICASSP_M3-cvc, Li_24_WCSP_extreme, Zhang_26_SPL_CMVC} encode key frames alongside auxiliary cues for conditional diffusion reconstruction, or~\cite{Ma_25_tomm_DiffVC} refine compressed latent features with diffusion priors at the decoder. Despite ongoing efforts toward single-step diffusion~\cite{Ma_25_VCIP_DiffVCOSD, Ma_26_arxiv_DiffVC-RT, Xue_26_CVPR_S2VC} and stronger compression capability~\cite{Zheng_26_CVPR_GVC1D, Mao_26_CVPR_GNVC-VD}, most approaches still incur heavy computational overhead that limits practical deployment even on high-end GPUs. Concurrently, GVC-RT~\cite{Dang_26_MM_GVCRT} eliminates expensive inference-time tokenization via an asymmetric latent coding architecture with a lightweight de-tokenizer for real-time generative video compression.

\section{Method}
\subsubsection{Overview.}
To facilitate effective temporal modeling and perceptual compression while minimizing latency, CGVC employs a causal video tokenizer to encode video sequences into a perceptually optimized latent space and compress the latent variables with causal temporal modeling. Let $\mathbf{X}=\{\mathbf{X}_0,\mathbf{X}_1,\ldots,\mathbf{X}_t,\ldots\}$ denote a video sequence, where $\mathbf{X}_t=\{x_{t,1},\ldots,x_{t,T}\}$ represents a group of original video frames, and each frame $x_{t,i}$ is in RGB format. CGVC divides video clips into I- and P-groups and treats a video clip as a whole for compression, where $\mathbf{X}_0$ denotes the I-group and $\mathbf{X}_t$ denotes the P-group. As illustrated in Figure~\ref{architecture}, a group of frames $\mathbf{X}_t$ is first encoded into a latent representation $L_t$ by the tokenizer encoder $\mathcal{E}$, which provides a compact perceptual representation for subsequent compression. The resulting latents are divided into I-latent $L_0$ and P-latent $L_t$. The causal latent codec then transforms and quantizes $L_t$ into $\hat{y}_t$ for entropy coding. To improve coding efficiency, it exploits spatial, channel, and temporal dependencies through the proposed Space-Channel-Temporal ConText (SCCTTX) model while conditioning on the previously reconstructed feature $\tilde{f}_{t-1}$ and the temporal cache that stores reconstructed latent features from previous groups for temporal context modeling. To avoid maintaining separate intra- and inter-frame codecs, both I- and P-latents are processed by a unified latent codec. For the first group, a learnable initial latent replaces unavailable temporal references, enabling the same entropy model to be applied throughout the entire sequence. Finally, $\mathcal{D}$ decodes $\hat{L}_t$ to obtain the reconstructed frames $\hat{\mathbf{X}}_t$, while propagating temporal context to the next group. The following sections describe each component in detail.

\begin{figure}[t]
    \centering
    \includegraphics[width=1\linewidth]{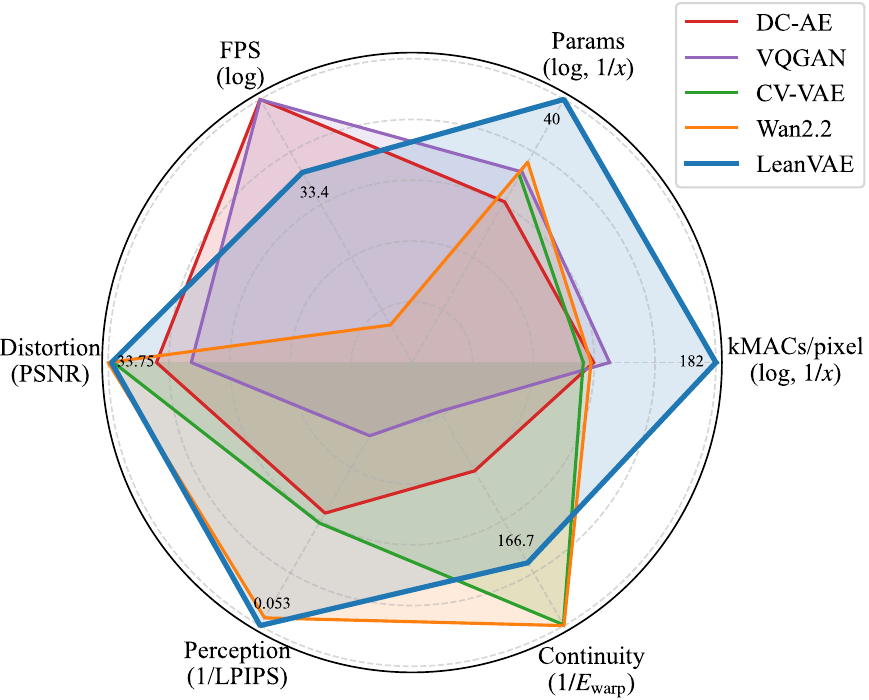}
    \caption{
        Quantitative comparison of different tokenizers. Metrics with large dynamic ranges are shown on a logarithmic scale; reciprocal transformations are applied where needed so that higher is better.
    }
    \label{fig:vae}
\end{figure}

\subsubsection{Tokenizer Design.}
To motivate the tokenizer selection in CGVC, we compare representative image tokenizers, including VQGAN~\cite{Esser_21_CVPR_VQGAN} and DC-AE~\cite{Chen_25_ICCV_DCAE15}, and video tokenizers, including LeanVAE~\cite{Cheng_25_ICCV_LeanVAE}, CV-VAE~\cite{Zhao_24_NeurIPS_cvvae}, and Wan2.2 tokenizer~\cite{Wan_25_arxiv_wan}. Figure~\ref{fig:vae} compares reconstruction quality, temporal consistency, computational efficiency, and decoding throughput, normalizing all metrics so that higher values indicate better performance. Image tokenizers provide decoding throughput of up to 120 FPS for 1080p reconstruction, but generally exhibit lower reconstruction quality and temporal consistency. In contrast, video tokenizers achieve better reconstruction quality and temporal continuity at lower decoding speed. Among the evaluated models, LeanVAE offers a favorable trade-off between reconstruction quality, complexity, and decoding efficiency, making it our tokenizer backbone.

Given the importance of temporal continuity in video compression, we prefer video tokenizers over image tokenizers. Video tokenizers can be further divided into causal and non-causal architectures. Non-causal models jointly process multiple frames, introducing substantial buffering latency, whereas causal models rely only on previously processed frames and require minimal buffering. Although causal architectures typically sacrifice a small amount of reconstruction quality due to their limited temporal receptive field, they are better suited for low-latency streaming. Considering efficiency, reconstruction quality, temporal consistency, and latency, LeanVAE's inherent causal architecture provides low buffering latency without modification. We validate CGVC on LeanVAE to prioritize decoding speed, leaving alternative tokenizers for future work.

\begin{figure}[t]
    \centering
    \includegraphics[width=1\linewidth]{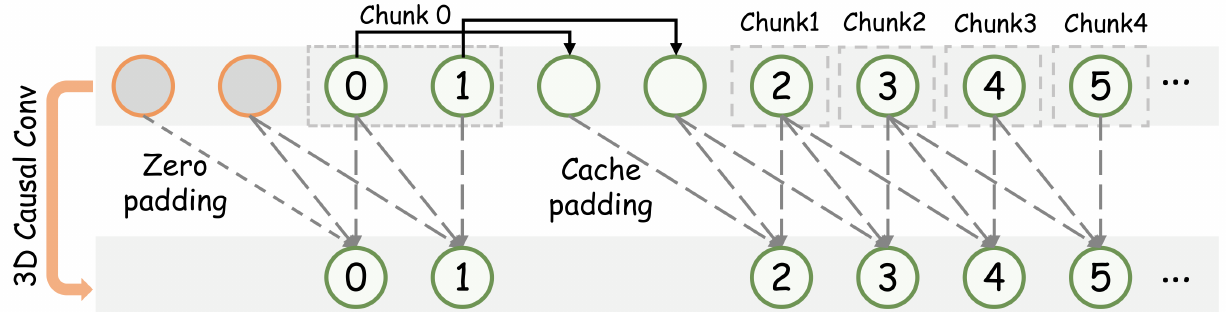}
    \caption{
        Temporal cache of 3D causal convolution with kernel size of 3.
    }
    \label{fig:cache}
\end{figure}

\subsubsection{Information Bottleneck of Tokenizer.}
Current tokenizers face an information bottleneck that limits both information retention and reconstruction fidelity. This bottleneck mainly arises from the aggressive dimensionality reduction adopted to reduce the computational cost of subsequent generative models. Specifically, an information bottleneck is introduced at the end of the encoder, where high-channel intermediate features are forcibly compressed into a low-dimensional latent with only a small number of channels $c$. Correspondingly, at the beginning of the decoder, a reverse information bottleneck expands the compact latent back into high-dimensional features for reconstruction. This design introduces a practical constraint in which semantically meaningful information must be concentrated into only $c=16$ channels or fewer to enable effective generation. Although such compact representations are beneficial for the generative capability of generative models, they are less favorable for information preservation and reconstruction fidelity~\cite{Yao_25_CVPR_VAVAE}. To mitigate this issue, CGVC revises the information bottleneck in the tokenizer. Specifically, instead of constraining the representation to the original 16-channel bottleneck, we expand the latent representation to 192 channels through a lightweight projection layer before entropy coding. The expanded bottleneck matches the channel dimensionality adopted by the latent codec, providing richer latent features for entropy modeling while preserving more information for high-fidelity reconstruction.

\subsubsection{Ensuring Temporal Continuity.}

Existing generative video compression methods~\cite{Qi_25_TCSVT_GLCVideo, Ma_25_tomm_DiffVC, Zheng_26_CVPR_GVC1D, Mao_26_CVPR_GNVC-VD} largely inherit the compression paradigm of NVC, where tokenizer-extracted features are compressed sequentially. However, temporal dependencies are primarily introduced through feature propagation before decoding, while explicit temporal modeling during entropy coding has received less attention.

To address this limitation, CGVC introduces causal temporal modeling within the latent codec. Specifically, the 2D convolutions are replaced with causal 3D convolutions~\cite{Yu_24_ICLR_tokenizer}, enabling entropy modeling to exploit temporal dependencies while restricting each output to historical information. Following causal video tokenizers~\cite{Cheng_25_ICCV_LeanVAE, Li_25_CVPR_WFVAE, Wan_25_arxiv_wan}, we further adopt a cache mechanism (Fig.~\ref{fig:cache}) that stores the last two reconstructed latent features from the previous group as temporal context. The cache is reused locally at both the encoder and decoder without additional transmission. With a temporal kernel size of three, it is initialized with two zero-padded dummy frames for the first group and updated with the last two reconstructed features.

This causal design improves cross-group temporal consistency without future-frame leakage. Matching the tokenizer's temporal stride, we set the group size to $T=4$ to reduce buffering latency, enabling low-latency streaming decoding compared with methods requiring larger temporal contexts~\cite{Mao_26_CVPR_GNVC-VD, Wan_25_ICASSP_M3-cvc, Li_24_WCSP_extreme, Zhang_26_SPL_CMVC}.

\begin{figure}[t]
    \centering
    \includegraphics[width=1\linewidth]{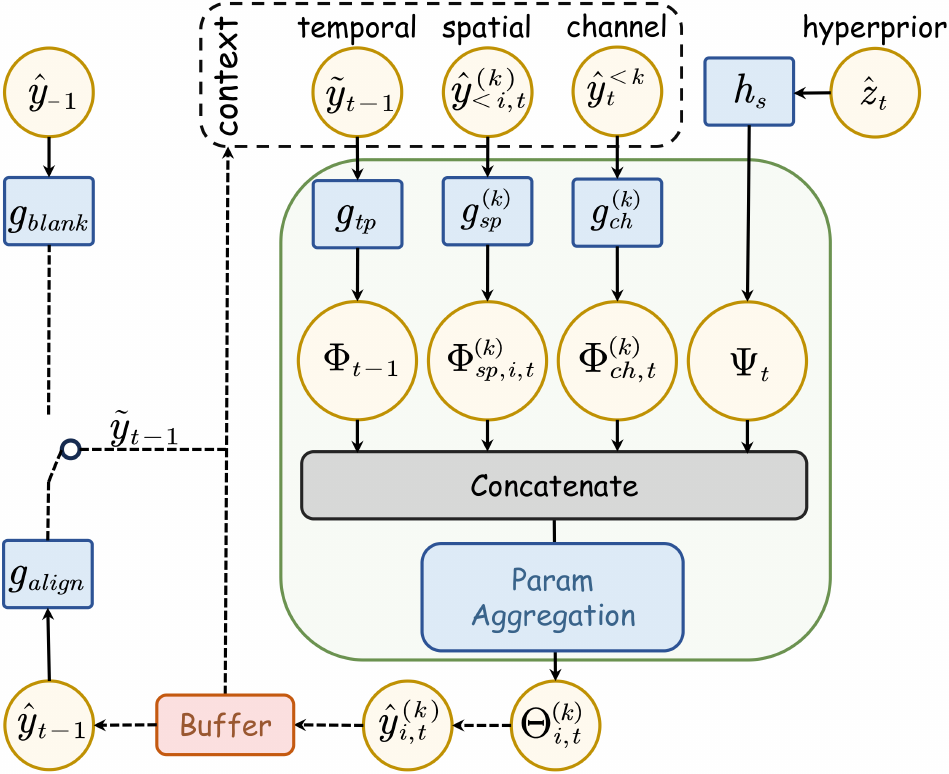}
    \caption{
        Diagram of space-channel-temporal context model.
    }
    \label{fig:sccttx}
\end{figure}

\begin{figure*}[t]
    \centering
    \includegraphics[width=1\linewidth]{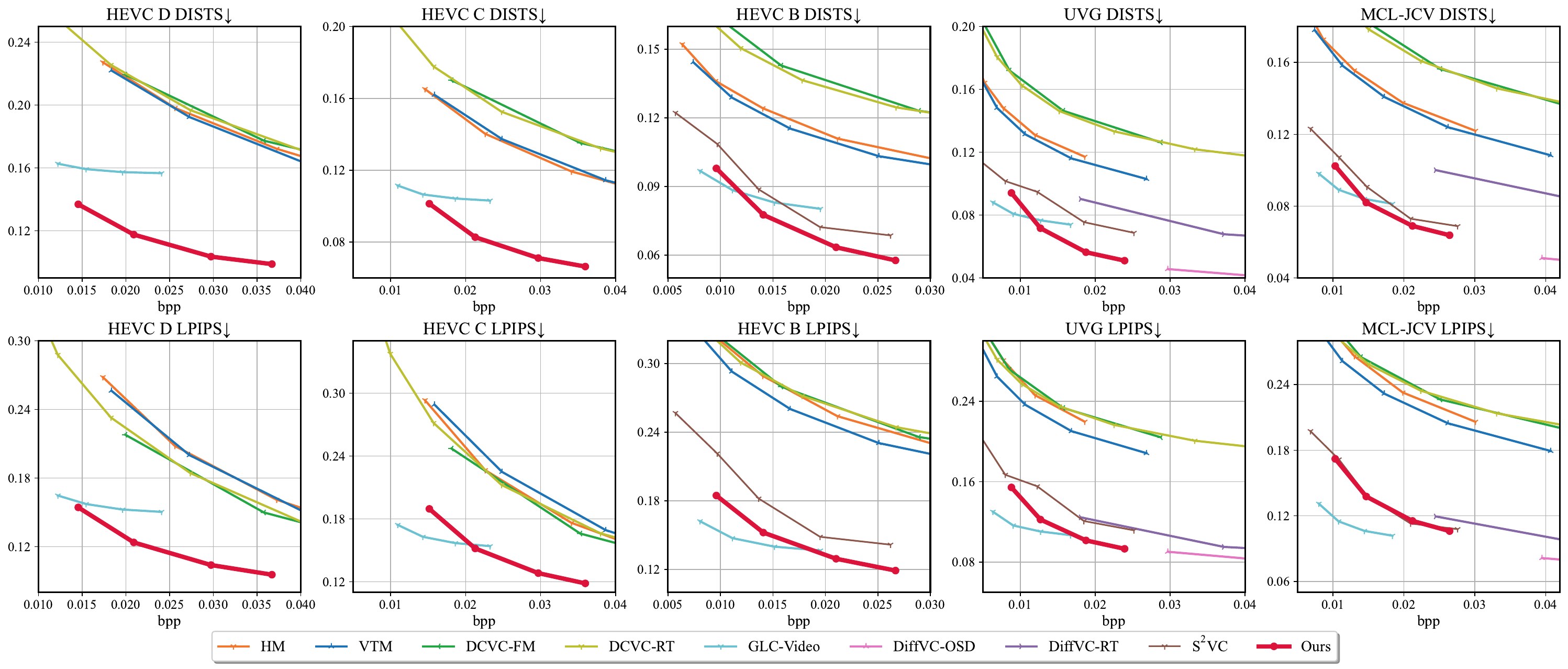}
    \caption{
    Numerical comparison results, where $\downarrow$ indicates lower values correspond to better performance.
    }
    \label{all}
\end{figure*}

\subsubsection{Unified Group Coding.}
Instead of maintaining separate coding pipelines for I- and P-groups, CGVC employs a unified latent codec. This design enables all latent groups to share a unified entropy model and optimization objective, avoiding duplicated parameters and simplifying both training and inference. Temporal dependencies are handled through the causal context modeling and cache mechanism described above. Unlike P-groups, the first I-group has no previous latent available as temporal context. To bridge this gap, we introduce a learnable feature $f_{-1}$ as an initial temporal reference. Specifically, $f_{-1}$ is spatially replicated to match the resolution of the current latent and refined by a blank feature refiner to obtain $\tilde{f}_{-1}$. The refined feature is then concatenated with the I-latent, enabling the same entropy model to process both I- and P-groups uniformly without separate models or multi-stage training, while reducing storage overhead and improving spatiotemporal generalization.

\subsubsection{Space-Channel-Temporal Context Model.}

Building upon the space-channel context model in ELIC~\cite{He_22_CVPR_ELIC}, which exploits spatial and channel redundancy, CGVC further introduces temporal context modeling to capture inter-frame redundancy. As illustrated in Figure~\ref{fig:sccttx}, the previously reconstructed latent $\hat{y}_{t-1}$ from the buffer is aligned by $g_{align}$ to obtain $\tilde{y}_{t-1}$, from which a temporal context extractor $g_{tp}$ derives the temporal prior $\Phi_{t-1}$. For the $k$-th channel group and spatial position $i$, the spatial context $\Phi_{sp,i,t}^{(k)}$, channel context $\Phi_{ch,t}^{(k)}$, temporal context $\Phi_{t-1}$, and hyperprior $\Psi_t$ are concatenated and fed into a location-wise aggregation network to predict the entropy parameters $\Theta_{i,t}^{(k)}$ for coding $\hat{y}_{i,t}^{(k)}$. After reconstruction, $\hat{y}_t$ is buffered and refined to generate the temporal prior for the next frame. To unify the compression of I- and P-latents, we initialize the first frame with a learnable latent $\hat{y}_{-1}$, which is refined by a blank feature refiner $g_{blank}$ before serving as the initial temporal prior.

\begin{figure*}[t]
    \centering
    \includegraphics[width=1\linewidth]{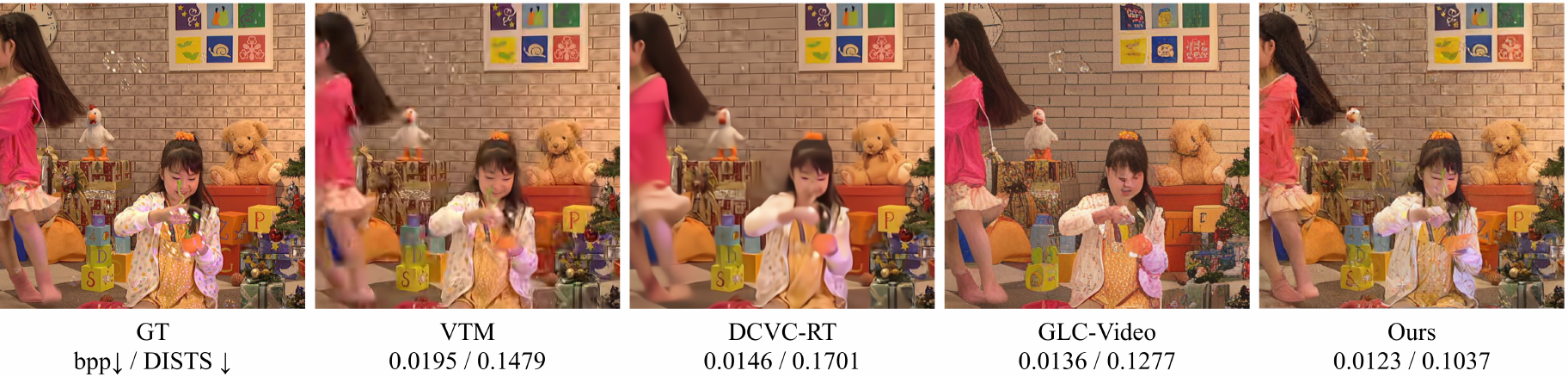}
    \caption{
    Visual comparison of different methods. Zoom in for best comparisons.
    }
    \label{visual}
\end{figure*}

\begin{figure*}[t]
    \centering
    \includegraphics[width=1\linewidth]{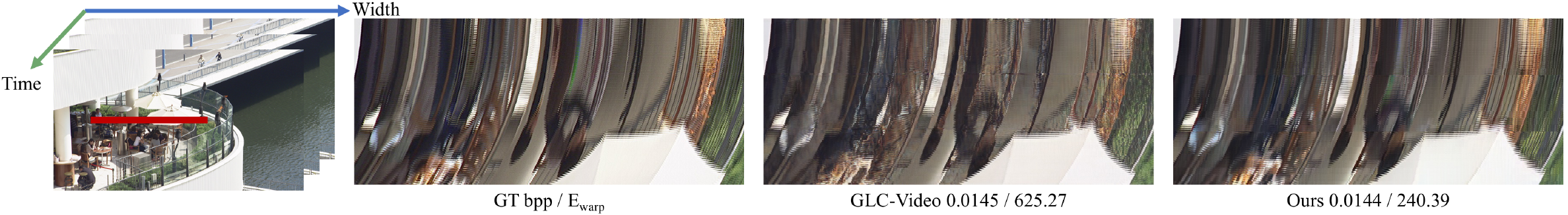}
    \caption{
    Visual comparison of temporal coherence by stacking the red line across consecutive frames.
    }
    \label{temporal_visual}
\end{figure*}

\begin{figure}[t]
    \centering
    \includegraphics[width=1\linewidth]{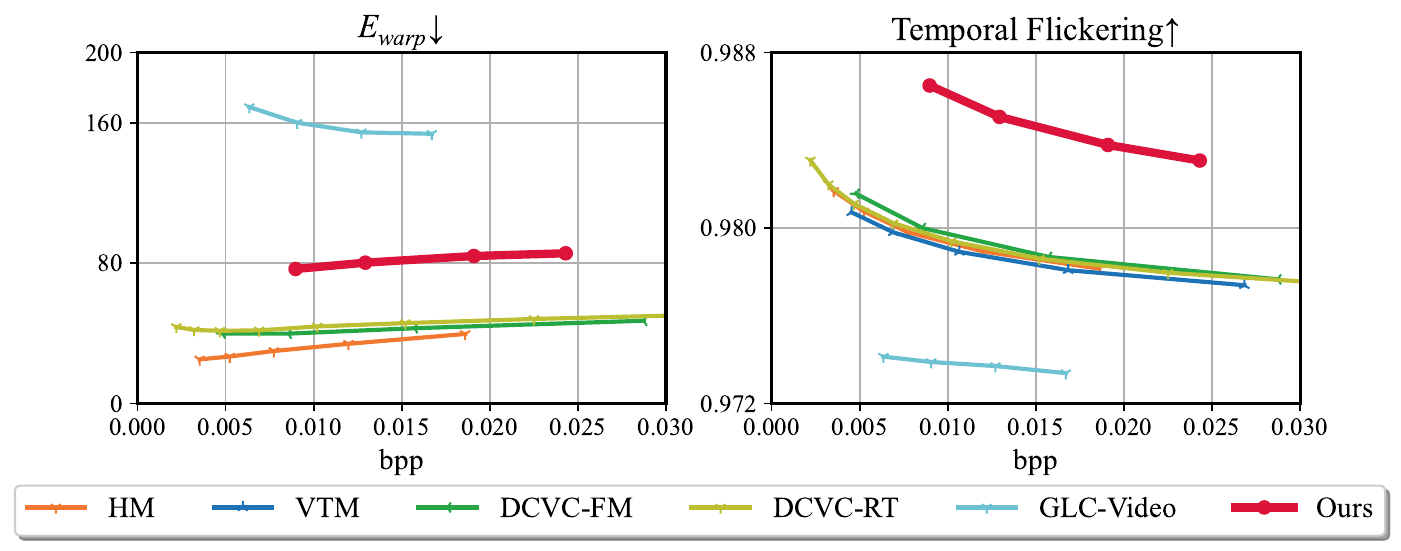}
    \caption{
    Temporal metric comparison of different methods on UVG dataset, where $\downarrow$ and $\uparrow$ indicate that lower and higher values correspond to better performance, respectively.
    }
    \label{temporal_metric}
\end{figure}
\section{Experiments}
\noindent\textbf{Training Settings.}
We train the model on 17,496 videos from OpenVid~\cite{Nan_25_ICLR_Openvid}. Frames are sampled with a stride of three, and clips are randomly cropped to $256\times256$ for training and $512\times512$ for high-resolution finetuning. We adopt the LeanVAE~\cite{Cheng_25_ICCV_LeanVAE} tokenizer and optimize the codec end-to-end with
\begin{equation}
\mathcal{L}=\sum_{t}\left[w_t \cdot \mathcal{R}(y_t) + \lambda\left(\lambda_d\mathcal{D}(\mathbf{X}_t,\hat{\mathbf{X}}_t)+\lambda_p\mathcal{P}(\mathbf{X}_t,\hat{\mathbf{X}}_t)\right)\right],
\end{equation}

\noindent where $\mathcal{R}$ denotes the bitrate (measured from the full bitstream size at inference), $\mathcal{D}$ denotes the distortion loss (MSE scaled by $255^2$), $\mathcal{P}$ denotes the perceptual loss (implemented with DISTS~\cite{Ding_22_TPAMI_DISTS}, CLIP~\cite{Radford_2021_ICML_CLIP}, and LPIPS~\cite{Zhang_2018_CVPR_LPIPS}), and $w_t=\frac{1}{1+0.1t}$ is a frame-wise weighting factor to compensate for accumulated temporal errors. We use AdamW with a batch size of 4 and a learning rate of $5\times10^{-6}$. The loss weights are $\lambda_d=10^{-4}$, $\lambda_p=1$, and $\lambda=0.5$ for the anchor model or $\{0.3,0.2,0.1,0.05\}$ for variable-rate training.

\noindent\textbf{Evaluation Settings.}
We evaluate our method in terms of perceptual quality and temporal consistency on full-resolution videos. Following prior studies~\cite{Li_24_CVPR_DCVCFM, Jia_25_CVPR_DCVCRT, Qi_25_TCSVT_GLCVideo}, we evaluate the first 96 frames of each test sequence. Input 8-bit YUV 4:2:0 sequences are converted to RGB following BT.709. Bits per pixel (bpp) is used to measure compression efficiency. For video quality assessment, we adopt widely used metrics, including LPIPS~\cite{Zhang_2018_CVPR_LPIPS}, DISTS~\cite{Ding_22_TPAMI_DISTS}, $E_{\mathrm{warp}}$~\cite{Lai_18_ECCV_Ewarp}, and VBench~\cite{Huang_24_CVPR_Vbench}. Among them, LPIPS and DISTS measure perceptual quality, while $E_{\mathrm{warp}}$ and VBench evaluate temporal consistency. We compare CGVC against representative baselines on the HEVC test set~\cite{Flynn_16_ITU_HEVC}, UVG~\cite{Mercat_20_MMsys_UVG}, and MCL-JCV~\cite{Wang_16_ICIP_MCL-JCV} datasets.

\noindent\textbf{Baselines.}
We compare our method against several representative state-of-the-art video compression approaches. For traditional codecs, including HM~\cite{Sullivan_2012_TCSVT_HEVC} and VTM~\cite{Adam_21_ICMEW_VVenC}, comparisons are conducted under the random access setting, since our framework introduces a small frame buffering latency. For distortion-oriented neural codecs, we evaluate DCVC-FM~\cite{Li_24_CVPR_DCVCFM} and DCVC-RT~\cite{Jia_25_CVPR_DCVCRT}. For perception-oriented methods, we include GLC-Video~\cite{Qi_25_TCSVT_GLCVideo}, S$^2$VC~\cite{Xue_26_CVPR_S2VC}, DiffVC-OSD~\cite{Ma_25_VCIP_DiffVCOSD}, and DiffVC-RT~\cite{Ma_26_arxiv_DiffVC-RT}. For methods with publicly available implementations, we re-evaluate them under a unified evaluation protocol to ensure fair comparison. For methods without released code or pretrained models, we report the results from their original papers.

\noindent\textbf{Main Results.}
The rate-perception curves are shown in Figure~\ref{all}. Our method achieves substantial gains on the low-resolution HEVC Class C and D datasets. Specifically, on the HEVC Class C dataset, our method achieves a 48.93\% BD-Rate reduction compared with GLC-Video under the same DISTS metric. While LPIPS performance on 1080p sequences falls slightly below that of GLC-Video at extremely low bitrates, our approach yields comparable or superior results in the higher bitrate regime. This gap likely stems from differences in training data, clip length, and optimization. Compared with diffusion-based methods such as DiffVC-OSD and DiffVC-RT, our framework delivers competitive perceptual quality at significantly lower computational cost and bitrate. On the UVG dataset, our method achieves an average BD-Rate reduction of 91.8\% compared with DCVC-RT under the same DISTS metric. Furthermore, CGVC maintains strong perceptual performance, particularly on low-resolution content and in the moderate bitrate range. Notably, in practical ultra-low-bitrate scenarios, low-resolution videos tend to dominate, as limited bandwidth rarely supports high-resolution transmission without severe perceptual degradation, matching CGVC's strengths.

\begin{table*}[!ht]
    \centering
    \caption{Runtime and complexity comparison of different video codecs on two GPUs and at two image resolutions. For methods without publicly available implementations, we report the results from their original publications. Such results are obtained on NVIDIA A800 GPUs and are marked with “*”. According to our observations, the A800 generally provides slightly higher throughput than the RTX 5090. Since some papers do not report the size of the I-frame model, “?” is used as a placeholder.}
    \label{speed}
    \begin{threeparttable}
    \small
    \resizebox{\textwidth}{!}{
        \begin{tabular}{c|c|c|c|c|c|c|c|c|c|c}
            \Xhline{1.0pt}
            \multirow{2}{*}{Method} 
            & \multicolumn{2}{c|}{Encoding RTX 3090~$\uparrow$} & \multicolumn{2}{c|}{Encoding RTX 5090~$\uparrow$} 
            & \multicolumn{2}{c|}{Decoding RTX 3090~$\uparrow$} & \multicolumn{2}{c|}{Decoding RTX 5090~$\uparrow$} & \multirow{2}{*}{kMACs/pixel~$\downarrow$} & \multirow{2}{*}{Params (M)~$\downarrow$} \\
            \cline{2-9}
            ~ & 1280$\times$768 & 1920$\times$1088 & 1280$\times$768 & 1920$\times$1088 & 1280$\times$768 & 1920$\times$1088 & 1280$\times$768 & 1920$\times$1088 & ~ & ~ \\
            \hline
            \hline
            DCVC-FM & 5.70 & 2.72 & 6.58 & 2.99 & 4.25 & 2.01 & 8.22 & 3.87 & 1406.78 & 26.59 + 18.34\\
            DCVC-RT & 117.98 & 56.70 & 128.17 & 99.53 & 144.26 & 76.92 & 118.53 & 71.37 & 205.26 & 45.65 + 20.69 \\
            GLC-Video & 7.64 & 3.79 & 15.94 & 7.90 & 3.26 & 1.51 & 6.62 & 3.02 & 3170.24 & 163.99 + 125.31 \\
            DiffVC-OSD & 0.85 & 0.31 & 1.76* & 0.67* & 1.11 & 0.40 & 2.33* & 0.87* & 9393.59 & ? + 1488.67 \\
            DiffVC-RT & 92.62 & 46.03 & 189.65* & 105.94* & 8.75 & 3.13 & 21.19* & 7.67* & 2462.36 & ? + 474.26 \\
            GNVC-VD & - & - & 17.24* & 6.53* & - & - & 2.59* & 0.64* & - & ? + 2334.5 \\
            Ours & 26.40 & 15.22 & 43.95 & 23.39 & 23.34 & 13.01 & 39.21 & 19.61 & 639.88 & 177.95 \\
            \Xhline{1.0pt}
        \end{tabular}
    }
    \end{threeparttable}
\end{table*}

\noindent\textbf{Visual Results.}
The visual comparison results are presented in Figure~\ref{visual}, where we compare reconstructions from different methods on sequences with diverse textures and structures. To better highlight the advantages of our approach, the bitrates of VVC, DCVC-RT, and GLC-Video are intentionally set slightly higher than ours. As shown in Figure~\ref{visual}, our method produces richer and more photorealistic textures at lower bitrates compared with competing approaches. VVC and DCVC-RT suffer from noticeable motion artifacts and loss of high-frequency details, resulting in blurry reconstructions and degraded perceptual quality. In contrast, our method preserves fine textures and accurately reconstructs contours and structural details. Although GLC-Video can generate visually plausible content, its reconstruction fidelity is relatively limited, particularly for complex textured regions, where it struggles to faithfully recover fine details. In contrast, CGVC reconstructs details much closer to the original frames, effectively reducing artifacts and blurriness.

\begin{figure}[t]
    \centering
    \includegraphics[width=\linewidth]{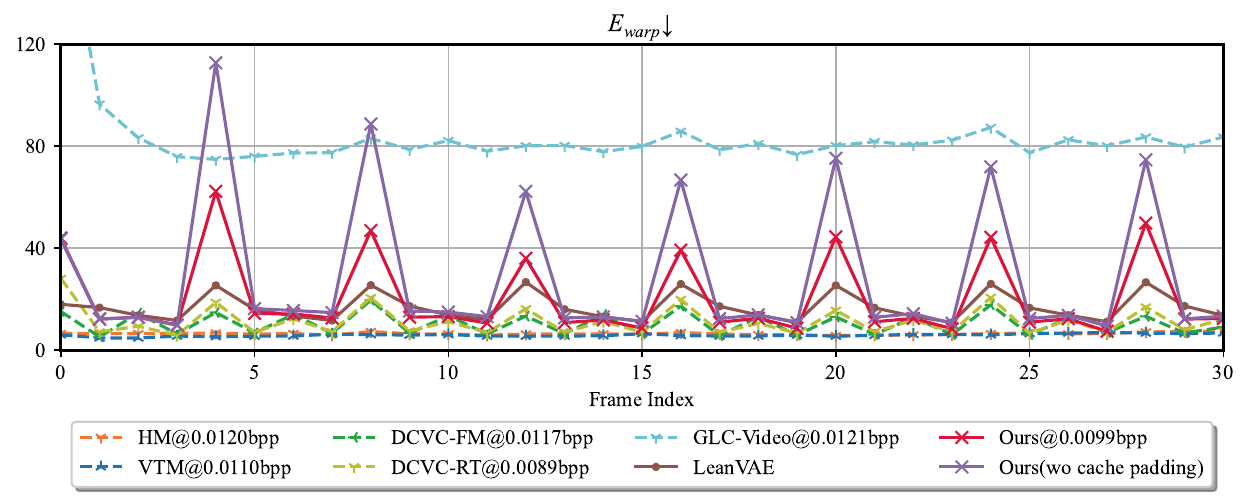}
    \caption{Temporal evolution of $E_{\mathrm{warp}}$ on Bosphorus sequence from the UVG dataset.}
    \label{fig:ewarp_timestep_Bosphorus}
\end{figure}

\noindent\textbf{Temporal Results.}
We evaluate temporal consistency using $E_{\mathrm{warp}}$~\cite{Lai_18_ECCV_Ewarp} and Temporal Flickering~\cite{Huang_24_CVPR_Vbench}, which directly measure within-sequence continuity rather than distribution-level quality like FVD. Traditional codecs and NVC methods generally maintain strong temporal continuity, while GLC-Video exhibits noticeable temporal instability. Therefore, we omit metrics such as FloLPIPS~\cite{Danier_22_PCS_Flolpips}, which provide limited discrimination of temporal artifacts in our setting. As shown in Figure~\ref{temporal_metric}, CGVC does not achieve the best $E_{\mathrm{warp}}$ performance compared with traditional and conventional NVC methods, mainly because these methods produce smoother reconstructions with fewer high-frequency details, naturally resulting in lower warping errors. In contrast, CGVC preserves richer textures while substantially improving temporal consistency over GLC-Video. Despite generating detailed content, CGVC achieves low temporal flickering, demonstrating stable temporal generation. Moreover, temporal consistency does not necessarily deteriorate at lower bitrates, as more compressed representations often lead to smoother and less dynamic reconstructions. Figure~\ref{temporal_visual} further confirms that CGVC maintains stable textures across frames, whereas GLC-Video exhibits noticeable fluctuations.

\noindent\textbf{Speed Analysis.}
Table~\ref{speed} presents the complexity analysis of neural and generative codecs, with our timings averaged over repeated stabilized runs. As a generative codec, our method achieves significantly better visual quality than DCVC-RT and DCVC-FM. Although our encoder retains the tokenizer encoder, resulting in somewhat lower encoding speed compared with DCVC-RT~\cite{Jia_25_CVPR_DCVCRT} and DiffVC-RT~\cite{Ma_26_arxiv_DiffVC-RT}, the overall complexity remains within an acceptable range. Compared with other generative codecs~\cite{Qi_25_TCSVT_GLCVideo, Ma_25_VCIP_DiffVCOSD, Ma_26_arxiv_DiffVC-RT, Mao_26_CVPR_GNVC-VD}, our method reduces computational cost by 79.82\% in kMACs/pixel relative to GLC-Video, while achieving comparable or superior perceptual quality and temporal consistency, and substantially improving decoding speed to 39.21 FPS (5.92$\times$) at 720p and 19.61 FPS (6.49$\times$) at 1080p on consumer-grade devices such as the RTX 5090. It is worth noting that DiffVC-RT~\cite{Ma_26_arxiv_DiffVC-RT} and GNVC-VD~\cite{Mao_26_CVPR_GNVC-VD} rely on batched multi-frame processing (8 and 25 frames, respectively) to improve throughput, further highlighting the speed advantage of our method. These results demonstrate the efficiency and practical applicability of our method across diverse deployment conditions.

\noindent\textbf{Temporal Cache.}
Figure~\ref{fig:ewarp_timestep_Bosphorus} presents the temporal evolution of the $E_{\mathrm{warp}}$ metric. Traditional and conventional neural codecs maintain consistently low $E_{\mathrm{warp}}$ values, while GLC-Video suffers from high temporal errors due to its image-based tokenizer without explicit temporal modeling. CGVC inherits strong intra-group temporal consistency from the video tokenizer, but temporal continuity across groups is relatively weaker. This issue is further amplified at ultra-low bitrates, where quantization variations across groups introduce additional temporal inconsistencies. Removing the decoder temporal cache significantly degrades inter-group continuity and slightly affects intra-group consistency, motivating 3D convolutions that naturally support temporal caching.

\begin{figure}[t]
    \centering
    \includegraphics[width=1\linewidth]{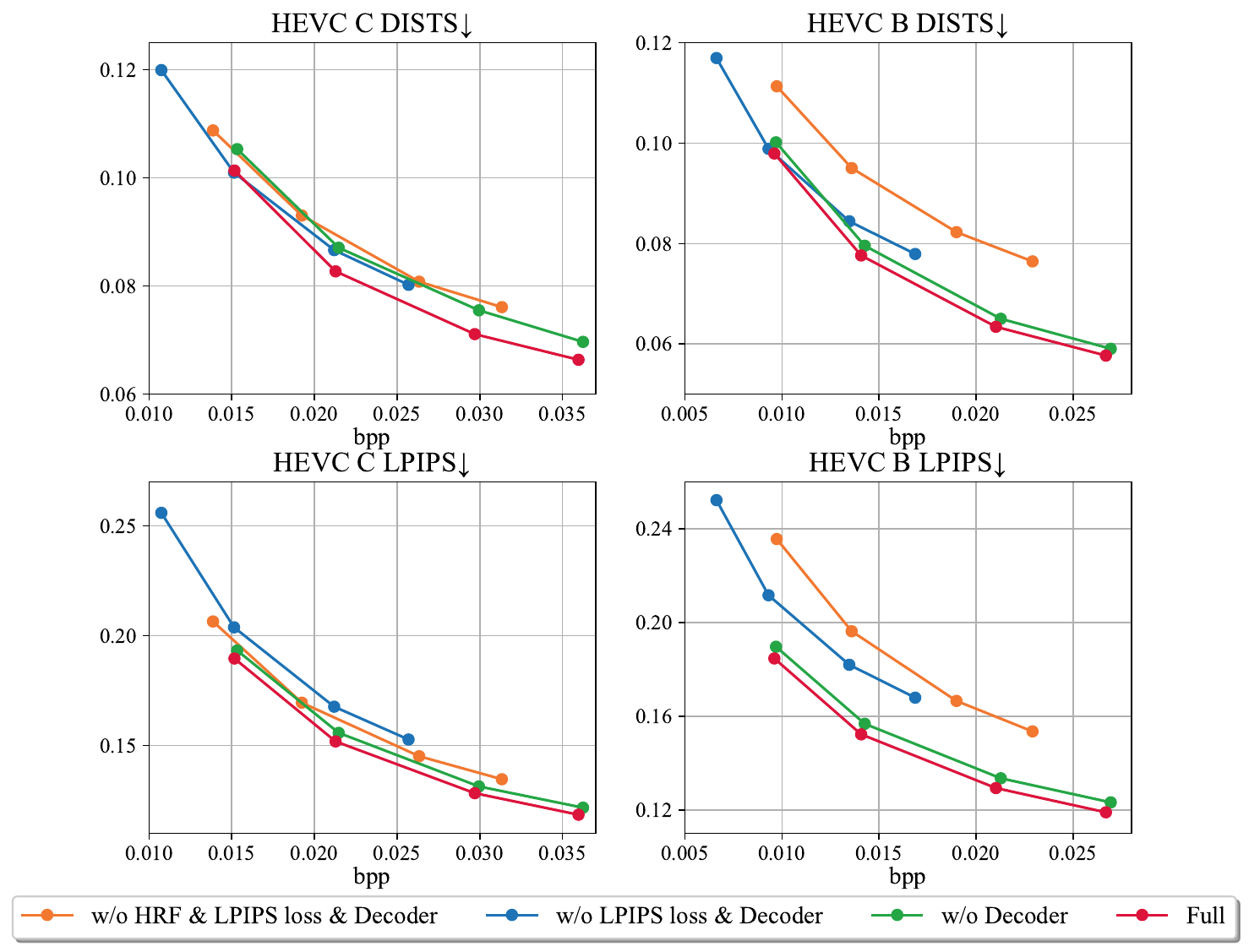}
    \caption{
        Ablation study on the training strategy.
    }
    \label{fig:ablation}
\end{figure}

\noindent\textbf{Training Strategy.}
Figure~\ref{fig:ablation} presents the ablation study of several key training strategies. The model is first pretrained at a resolution of $256\times256$ and subsequently finetuned at $512\times512$. By introducing high-resolution finetuning (HRF), the performance on the 1080p dataset is significantly improved, while a slight gain in DISTS is also observed on the 480p HEVC Class C dataset. We initially adopt DISTS as the primary perceptual optimization objective. Further incorporating LPIPS during the finetuning stage does not degrade the DISTS performance, while substantially improving the LPIPS metric. In addition, further finetuning only the reconstruction-related modules consistently improves the performance across datasets with different resolutions, without introducing additional model complexity.

\section{Conclusion}

In this paper, we present CGVC, a practical \textit{C}ausal \textit{G}enerative \textit{V}ideo \textit{C}ompression framework that addresses the challenges of computational efficiency, temporal consistency, and training complexity in existing generative video compression methods. We identify tokenizer design as an important aspect of generative video compression, influencing reconstruction quality, temporal consistency, and computational efficiency, and adopt an efficient causal video tokenizer with an expanded bottleneck as the backbone of CGVC. We further propose causal latent coding with cache padding to preserve temporal consistency under low-latency sequential processing, together with a unified group coding framework that jointly processes I- and P-groups within a single model. These designs balance perceptual quality, temporal consistency, and practical efficiency, demonstrating the potential of efficient generative video compression.

\section*{Acknowledgments}
This work was supported by the National Key Research and Development Program of China under Grant 2025YFF0514400, the National Natural Science Foundation of China (62622124, 62471290, 62331014), and STCSM under Grant 22DZ2229005.

\bibliography{aaai2027}

@String(PAMI   = {IEEE Trans. Pattern Anal. Mach. Intell.})

@String(TCSVT  = {IEEE Trans. Circuits Syst. Video Technol.})

@String(SPL    = {IEEE Signal Process. Lett.})

@String(CVPR   = {Proc. IEEE/CVF Conf. Comput. Vis. Pattern Recognit.})

@String(ICCV   = {Proc. IEEE/CVF Int. Conf. Comput. Vis.})

@String(ECCV   = {Proc. Eur. Conf. Comput. Vis.})

@String(NeurIPS= {Adv. Neural Inf. Process. Syst.})

@String(ICLR   = {Int. Conf. Learn. Represent.})

@String(ICML   = {Int. Conf. Mach. Learn.})

@String(AAAI   = {Proc. AAAI Conf. Artif. Intell.})

@String(IJCAI  = {Proc. Int. Joint Conf. Artif. Intell.})

@String(MM  = {Proc. ACM Int. Conf. Multimedia})

@String(ICASSP = {Proc. IEEE Int. Conf. Acoust. Speech Signal Process.})

@String(ICIP   = {Proc. IEEE Int. Conf. Image Process.})

@String(MMSYS = {Proc. ACM Multimedia Syst. Conf.})

@String(ICMEW = {Proc. IEEE Int. Conf. Multimedia Expo Workshops})

@String(ISCAS = {Proc. IEEE Int. Symp. Circuits Syst.})

@String(TOMM = {ACM Trans. Multimedia Comput. Commun. Appl.})

@String(WCSP = {Proc. Int. Conf. Wireless Commun. Signal Process.})

@String(VCIP = {Proc. IEEE Vis. Commun. Image Process.})

@String(JETCAS = {IEEE J. Emerg. Sel. Topics Circuits Syst.})

@String(VI = {Visual Intelligence})

@String(PCS = {Proc. Picture Coding Symp.})

@String(TBC = {IEEE Trans. Broadcast.})

@article{Sullivan_2012_TCSVT_HEVC,
  author  = {Gary J. Sullivan and
             Jens{-}Rainer Ohm and
             Woojin Han and
             Thomas Wiegand},
  title   = {Overview of the High Efficiency Video Coding {(HEVC)} Standard},
  journal = TCSVT,
  volume  = {22},
  number  = {12},
  pages   = {1649--1668},
  year    = {2012}
}

@article{Bross_2021_TCSVT_VVC,
  author   = {Benjamin Bross and Ye-Kui Wang and Yan Ye and Shan Liu and Jianle Chen and Gary J. Sullivan and Jens-Rainer Ohm},
  title    = {Overview of the Versatile Video Coding ({VVC}) Standard and its Applications},
  journal  = TCSVT,
  year     = {2021},
  volume   = {31},
  number   = {10},
  pages    = {3736--3764}
}

@inproceedings{Chen_25_ICCV_HyTIP,
    title     = {{HyTIP}: Hybrid Temporal Information Propagation for Masked Conditional Residual Video Coding},
    author    = {Chen, Yi-Hsin and Yao, Yi-Chen and Ho, Kuan-Wei and Wu, Chun-Hung and Phung, Huu-Tai and Benjak, Martin and Ostermann, J{\"o}rn and Peng, Wen-Hsiao},
    booktitle = ICCV,
    pages     = {17889--17898},
    year      = {2025}
}

@inproceedings{Liao_25_MM_EHVC,
  title={{EHVC}: Efficient Hierarchical Reference and Quality Structure for Neural Video Coding},
  author={Liao, Junqi and Wu, Yaojun and Lin, Chaoyi and Deng, Zhipin and Li, Li and Liu, Dong and Sun, Xiaoyan},
  booktitle=MM,
  pages={5198--5207},
  year={2025}
}

@inproceedings{Blau_2019_ICML_Rethinking,
  author    = {Yochai Blau and
               Tomer Michaeli},
  title     = {Rethinking Lossy Compression: The Rate-Distortion-Perception Tradeoff},
  booktitle = ICML,
  pages     = {675--685},
  publisher = {},
  year      = {2019}
}

@inproceedings{Li_25_ISCAS_DVMAF,
  title={Differentiable {VMAF}: A trainable metric for optimizing video compression codec},
  author={Li, Jiangchuan and Zhou, Chuqin and Chen, Yunuo and Lu, Guo},
  booktitle=ISCAS,
  pages={1--5},
  year={2025},
  organization={IEEE}
}

@inproceedings{Goodfellow_2014_NeurIPS_GAN,
  title     = {Generative adversarial nets},
  author    = {Goodfellow, Ian and Pouget-Abadie, Jean and Mirza, Mehdi and Xu, Bing and Warde-Farley, David and Ozair, Sherjil and Courville, Aaron and Bengio, Yoshua},
  booktitle = NeurIPS,
  volume    = {27},
  year      = {2014}
}

@inproceedings{Yang_22_IJCAI_PLVC,
  author       = {Ren Yang and
                  Radu Timofte and
                  Luc Van Gool},
  title        = {Perceptual Learned Video Compression with Recurrent Conditional {GAN}},
  booktitle    = IJCAI,
  pages        = {1537--1544},
  year         = {2022}
}

@inproceedings{Li_23_MM_HVFVC,
  author       = {Meng Li and
                  Yibo Shi and
                  Jing Wang and
                  Yunqi Huang},
  title        = {High Visual-Fidelity Learned Video Compression},
  booktitle    = MM,
  pages        = {8057--8066},
  publisher    = {},
  year         = {2023}
}

@inproceedings{Shukor_22_MM_SGANC,
  title={Video coding using learned latent {GAN} compression},
  author={Shukor, Mustafa and Damodaran, Bharath Bhushan and Yao, Xu and Hellier, Pierre},
  booktitle=MM,
  pages={2239--2248},
  year={2022}
}

@article{Qi_25_TCSVT_GLCVideo,
  title={Generative latent coding for ultra-low bitrate image and video compression},
  author={Qi, Linfeng and Jia, Zhaoyang and Li, Jiahao and Li, Bin and Li, Houqiang and Lu, Yan},
  journal=TCSVT,
  volume={35},
  number={10},
  pages={10500--10515},
  year={2025},
  publisher={IEEE}
}

@inproceedings{Zheng_26_CVPR_GVC1D,
  title={Generative Video Compression with One-Dimensional Latent Representation},
  author={Zheng, Zihan and Jia, Zhaoyang and Xue, Naifu and Li, Jiahao and Li, Bin and Guo, Zongyu and Zhang, Xiaoyi and Chen, Zhenghao and Li, Houqiang and Lu, Yan},
  booktitle=CVPR,
  year={2026}
}

@inproceedings{Ma_25_VCIP_DiffVCOSD,
  author={Ma, Wenzhuo and Chen, Zhenzhong},
  booktitle=VCIP, 
  title={{DiffVC-OSD}: One-Step Diffusion-based Perceptual Neural Video Compression Framework}, 
  year={2025},
  pages={1--5}
}

@inproceedings{Mao_26_CVPR_GNVC-VD,
  title={Generative Neural Video Compression via Video Diffusion Prior},
  author={Mao, Qi and Cheng, Hao and Yang, Tinghan and Jin, Libiao and Ma, Siwei},
  booktitle=CVPR,
  year={2026}
}

@inproceedings{Zhou_25_AAAI_controllable,
  title={Controllable distortion-perception tradeoff through latent diffusion for neural image compression},
  author={Zhou, Chuqin and Lu, Guo and Li, Jiangchuan and Chen, Xiangyu and Cheng, Zhengxue and Song, Li and Zhang, Wenjun},
  booktitle=AAAI,
  volume={39},
  pages={10725--10733},
  year={2025}
}

@article{Ma_25_tomm_DiffVC,
  title={Diffusion-based perceptual neural video compression with temporal diffusion information reuse},
  author={Ma, Wenzhuo and Chen, Zhenzhong},
  journal=TOMM,
  volume={21},
  number={12},
  pages={1--22},
  year={2025},
  publisher={ACM New York, NY}
}

@article{Zhou_25_VI_tvc,
  title={{TVC}: tokenized video compression with ultra-low bit rate},
  author={Zhou, Lebin and Ruan, Cihan and Ling, Nam and Chen, Zhenghao and Wang, Wei and Jiang, Wei},
  journal=VI,
  volume={3},
  number={1},
  pages={25},
  year={2025},
  publisher={Springer}
}

@inproceedings{Xue_26_CVPR_S2VC,
  title={Single-step Diffusion-based Video Coding with Semantic-Temporal Guidance},
  author={Xue, Naifu and Jia, Zhaoyang and Li, Jiahao and Li, Bin and Zheng, Zihan and Zhang, Yuan and Lu, Yan},
  booktitle=CVPR,
  year={2026}
}

@article{Ma_26_arxiv_DiffVC-RT,
  title={{DiffVC-RT}: Towards Practical Real-Time Diffusion-based Perceptual Neural Video Compression},
  author={Ma, Wenzhuo and Chen, Zhenzhong},
  journal={arXiv preprint arXiv:2601.20564},
  year={2026}
}

@inproceedings{Hu_2021_CVPR_FVC,
  author    = {Zhihao Hu and
               Guo Lu and
               Dong Xu},
  title     = {{FVC:} {A} New Framework Towards Deep Video Compression in Feature Space},
  booktitle = CVPR,
  pages     = {1502--1511},
  publisher = {},
  year      = {2021}
}

@inproceedings{Li_24_CVPR_DCVCFM,
  author       = {Jiahao Li and
                  Bin Li and
                  Yan Lu},
  title        = {Neural Video Compression with Feature Modulation},
  booktitle    = CVPR,
  pages        = {26099--26108},
  publisher    = {{IEEE}},
  year         = {2024}
}

@article{Du_26_TCSVT_LLMLossless,
  title={Large Language Model for Lossless Image Compression with Visual Prompts},
  author={Du, Junhao and Zhou, Chuqin and Cao, Ning and Chen, Gang and Chen, Yunuo and Cheng, Zhengxue and Song, Li and Lu, Guo and Zhang, Wenjun},
  journal=TCSVT,
  year={2026},
  publisher={IEEE}
}

@inproceedings{Lu_2019_CVPR_DVC,
  author    = {Guo Lu and
               Wanli Ouyang and
               Dong Xu and
               Xiaoyun Zhang and
               Chunlei Cai and
               Zhiyong Gao},
  title     = {{DVC:} An End-To-End Deep Video Compression Framework},
  booktitle = CVPR,
  pages     = {11006--11015},
  publisher = {},
  year      = {2019}
}

@inproceedings{Li_21_NeurIPS_DCVC,
  author       = {Jiahao Li and
                  Bin Li and
                  Yan Lu},
  title        = {Deep Contextual Video Compression},
  booktitle    = NeurIPS,
  pages        = {18114--18125},
  year         = {2021}
}

@inproceedings{Jia_25_CVPR_DCVCRT,
  author       = {Zhaoyang Jia and
                  Bin Li and
                  Jiahao Li and
                  Wenxuan Xie and
                  Linfeng Qi and
                  Houqiang Li and
                  Yan Lu},
  title        = {Towards Practical Real-Time Neural Video Compression},
  booktitle    = CVPR,
  pages        = {12543--12552},
  year         = {2025}
}

@inproceedings{Mentzer_2022_NeurIPS_VCT,
  title={{VCT}: A Video Compression Transformer},
  author={Mentzer, Fabian and Toderici, George and Minnen, David and Caelles, Sergi and Hwang, Sung Jin and Lucic, Mario and Agustsson, Eirikur},
  booktitle=NeurIPS,
  volume={35},
  pages={13091--13103},
  year={2022}
}

@inproceedings{Mentzer_22_ECCV_NVCGAN,
  title={Neural video compression using {GAN}s for detail synthesis and propagation},
  author={Mentzer, Fabian and Agustsson, Eirikur and Ball{\'e}, Johannes and Minnen, David and Johnston, Nick and Toderici, George},
  booktitle=ECCV,
  pages={562--578},
  year={2022},
  organization={Springer}
}

@inproceedings{Zhu_22_PCS_STFT,
  title={Perceptual video coding based on semantic-guided texture detection and synthesis},
  author={Zhu, Chen and Lu, Guo and Xie, Rong and Song, Li},
  booktitle=PCS,
  pages={217--221},
  year={2022},
  organization={IEEE}
}

@article{Ling_26_TBC_FreeGVC,
  title={{Free-GVC}: Towards training-free extreme generative video compression with temporal coherence},
  author={Ling, Xiaoyue and Zhou, Chuqin and Li, Chunyi and Chen, Yunuo and Tian, Yuan and Lu, Guo and Zhang, Wenjun},
  journal=TBC,
  year={2026},
  publisher={IEEE}
}

@inproceedings{Chen_26_ECCV_NeFIC,
  title={Next-Frame Decoding for Ultra-Low-Bitrate Image Compression with Video Diffusion Priors},
  author={Chen, Yunuo and Zhou, Chuqin and Li, Jiangchuan and Ling, Xiaoyue and He, Bing and Dai, Jincheng and Song, Li and Lu, Guo},
  booktitle=ECCV,
  year={2026}
}

@article{Zhou_26_TCSVT_DualRep,
  title={Dual-Representation Image Compression at Ultra-Low Bitrates via Explicit Semantics and Implicit Textures},
  author={Zhou, Chuqin and Ling, Xiaoyue and Chen, Yunuo and Dai, Jincheng and Lu, Guo and Zhang, Wenjun},
  journal=TCSVT,
  year={2026},
  publisher={IEEE}
}

@article{Du_24_JETCAS_Cgvc-t,
  title={{CGVC-T}: Contextual generative video compression with transformers},
  author={Du, Pengli and Liu, Ying and Ling, Nam},
  journal=JETCAS,
  volume={14},
  number={2},
  pages={209--223},
  year={2024},
  publisher={IEEE}
}

@inproceedings{Wan_25_ICASSP_M3-cvc,
  title={{M3-CVC}: Controllable video compression with multimodal generative models},
  author={Wan, Rui and Zheng, Qi and Fan, Yibo},
  booktitle=ICASSP,
  pages={1--5},
  year={2025},
  organization={IEEE}
}

@inproceedings{Li_24_WCSP_extreme,
  title={Extreme video compression with prediction using pre-trained diffusion models},
  author={Li, Bohan and Liu, Yiming and Niu, Xueyan and Bai, Bo and Han, Wei and Deng, Lei and G{\"u}nd{\"u}z, Deniz},
  booktitle=WCSP,
  pages={1449--1455},
  year={2024},
  organization={IEEE}
}

@article{Zhang_26_SPL_CMVC,
  title={When Video Compression Meets Multimodal Large Language Models: A Unified Paradigm for Cross-Modality Video Compression},
  author={Zhang, Pingping and Li, Jinlong and Chen, Kecheng and Wang, Meng and Xu, Long and Li, Haoliang and Sebe, Nicu and Kwong, Sam and Wang, Shiqi},
  journal=SPL,
  volume={33},
  pages={1716--1720},
  year={2026},
  publisher={IEEE}
}

@inproceedings{Esser_21_CVPR_VQGAN,
  author       = {Patrick Esser and
                  Robin Rombach and
                  Bj{\"{o}}rn Ommer},
  title        = {Taming Transformers for High-Resolution Image Synthesis},
  booktitle    = CVPR,
  pages        = {12873--12883},
  publisher    = {},
  year         = {2021}
}

@inproceedings{Chen_25_ICCV_DCAE15,
  title={{DC-AE 1.5}: Accelerating Diffusion Model Convergence with Structured Latent Space},
  author={Chen, Junyu and Zou, Dongyun and He, Wenkun and Chen, Junsong and Xie, Enze and Han, Song and Cai, Han},
  booktitle=ICCV,
  pages={19628--19637},
  year={2025}
}

@inproceedings{Cheng_25_ICCV_LeanVAE,
  title={{LeanVAE}: An Ultra-Efficient Reconstruction {VAE} for Video Diffusion Models},
  author={Cheng, Yu and Yuan, Fajie},
  booktitle=ICCV,
  pages={15692--15702},
  year={2025}
}

@inproceedings{Zhao_24_NeurIPS_cvvae,
  author       = {Sijie Zhao and
                  Yong Zhang and
                  Xiaodong Cun and
                  Shaoshu Yang and
                  Muyao Niu and
                  Xiaoyu Li and
                  Wenbo Hu and
                  Ying Shan},
  title        = {{CV-VAE:} {A} Compatible Video {VAE} for Latent Generative Video Models},
  booktitle    = NeurIPS,
  year         = {2024}
}

@article{Wan_25_arxiv_wan,
    author       = {{Wan Team}},
    year={2025},
    title        = {Wan: Open and Advanced Large-Scale Video Generative Models},
    journal={arXiv preprint arXiv:2503.20314}
}

@inproceedings{Yao_25_CVPR_VAVAE,
  author       = {Jingfeng Yao and
                  Bin Yang and
                  Xinggang Wang},
  title        = {Reconstruction vs. Generation: Taming Optimization Dilemma in Latent Diffusion Models},
  booktitle    = CVPR,
  pages        = {15703--15712},
  publisher    = {},
  year         = {2025}
}

@inproceedings{Yu_24_ICLR_tokenizer,
    title={Language Model Beats Diffusion--Tokenizer is Key to Visual Generation},
    author={Yu, Lijun and Lezama, Jos{\'e} and Gundavarapu, Nitesh B and Versari, Luca and Sohn, Kihyuk and Minnen, David and Cheng, Yong and Birodkar, Vighnesh and Gupta, Agrim and Gu, Xiuye and others},
    booktitle=ICLR,
    year={2024}
}

@inproceedings{Li_25_CVPR_WFVAE,
  title={{WF-VAE}: Enhancing Video {VAE} by wavelet-driven energy flow for latent video diffusion model},
  author={Li, Zongjian and Lin, Bin and Ye, Yang and Chen, Liuhan and Cheng, Xinhua and Yuan, Shenghai and Yuan, Li},
  booktitle = CVPR,
  pages={17778--17788},
  year={2025}
}

@inproceedings{He_22_CVPR_ELIC,
  author       = {Dailan He and
                  Ziming Yang and
                  Weikun Peng and
                  Rui Ma and
                  Hongwei Qin and
                  Yan Wang},
  title        = {{ELIC:} Efficient Learned Image Compression with Unevenly Grouped
                  Space-Channel Contextual Adaptive Coding},
  booktitle    = CVPR,
  pages        = {5708--5717},
  publisher    = {{IEEE}},
  year         = {2022}
}

@inproceedings{Nan_25_ICLR_Openvid,
  title={{OpenVid-1M}: A Large-Scale High-Quality Dataset for Text-to-video Generation},
  author={Nan, Kepan and Xie, Rui and Zhou, Penghao and Fan, Tiehan and Yang, Zhenheng and Chen, Zhijie and Li, Xiang and Yang, Jian and Tai, Ying},
  booktitle = ICLR,
  publisher = {},
  year      = {2025}
}

@ARTICLE{Ding_22_TPAMI_DISTS,
  author={Ding, Keyan and Ma, Kede and Wang, Shiqi and Simoncelli, Eero P.},
  journal=PAMI, 
  title={Image Quality Assessment: Unifying Structure and Texture Similarity}, 
  year={2022},
  volume={44},
  number={5},
  pages={2567-2581}
}

@inproceedings{Radford_2021_ICML_CLIP,
  title={Learning Transferable Visual Models From Natural Language Supervision},
  author={Radford, Alec and Kim, Jong Wook and Hallacy, Chris and Ramesh, Aditya and Goh, Gabriel and Agarwal, Sandhini and Sastry, Girish and Askell, Amanda and Mishkin, Pamela and Clark, Jack and Krueger, Gretchen and Sutskever, Ilya},
  booktitle=ICML,
  pages={8748--8763},
  year={2021}
}

@inproceedings{Zhang_2018_CVPR_LPIPS,
  author    = {Richard Zhang and
               Phillip Isola and
               Alexei A. Efros and
               Eli Shechtman and
               Oliver Wang},
  title     = {The Unreasonable Effectiveness of Deep Features as a Perceptual Metric},
  booktitle = CVPR,
  pages     = {586--595},
  publisher = {},
  year      = {2018}
}

@inproceedings{Lai_18_ECCV_Ewarp,
  title={Learning blind video temporal consistency},
  author={Lai, Wei-Sheng and Huang, Jia-Bin and Wang, Oliver and Shechtman, Eli and Yumer, Ersin and Yang, Ming-Hsuan},
  booktitle=ECCV,
  pages={170--185},
  year={2018}
}

@inproceedings{Huang_24_CVPR_Vbench,
  title={{VBench}: Comprehensive benchmark suite for video generative models},
  author={Huang, Ziqi and He, Yinan and Yu, Jiashuo and Zhang, Fan and Si, Chenyang and Jiang, Yuming and Zhang, Yuanhan and Wu, Tianxing and Jin, Qingyang and Chanpaisit, Nattapol and others},
  booktitle=CVPR,
  pages={21807--21818},
  year={2024}
}

@article{Flynn_16_ITU_HEVC,
  title={{Common Test Conditions and Software Reference Configurations for HEVC Range Extensions, document JCTVC-N1006}},
  author={Flynn, D and Sharman, K and Rosewarne, C},
  journal={Joint Collaborative Team on Video Coding (JCT-VC) of ITU-T SG 16 WP 3 and ISO/IEC JTC 1/SC 29/WG 11},
  year={2013}
}

@inproceedings{Mercat_20_MMsys_UVG,
  title={{UVG dataset: 50/120fps 4K sequences for video codec analysis and development}},
  author={Mercat, Alexandre and Viitanen, Marko and Vanne, Jarno},
  booktitle=MMSYS,
  pages={297--302},
  year={2020}
}

@inproceedings{Wang_16_ICIP_MCL-JCV,
  title={{MCL-JCV}: a {JND}-based {H.264/AVC} video quality assessment dataset},
  author={Wang, Haiqiang and Gan, Weihao and Hu, Sudeng and Lin, Joe Yuchieh and Jin, Lina and Song, Longguang and Wang, Ping and Katsavounidis, Ioannis and Aaron, Anne and Kuo, C-C Jay},
  booktitle=ICIP,
  pages={1509--1513},
  year={2016},
  organization={IEEE}
}

@inproceedings{Adam_21_ICMEW_VVenC,
  author    = {Wieckowski, Adam and Brandenburg, Jens and Hinz, Tobias and Bartnik, Christian and George, Valeri and Hege, Gabriel and Helmrich, Christian and Henkel, Anastasia and Lehmann, Christian and Stoffers, Christian and Zupancic, Ivan and Bross, Benjamin and Marpe, Detlev},
  title     = {{VVenC}: An Open and Optimized {VVC} Encoder Implementation},
  pages     = {1--2},
  booktitle = ICMEW,
  year      = {2021},
}

@inproceedings{Danier_22_PCS_Flolpips,
  title={{FloLPIPS}: A bespoke video quality metric for frame interpolation},
  author={Danier, Duolikun and Zhang, Fan and Bull, David},
  booktitle=PCS,
  pages={283--287},
  year={2022},
  organization={IEEE}
}

@inproceedings{Dang_26_MM_GVCRT,
  title={{GVC-RT}: Towards Real-Time Generative Video Compression at Ultra-Low Bitrates},
  author={Dang, Tianjian and Wang, Sixian and Luo, Lei and Lu, Guo and Dai, Jincheng},
  booktitle=MM,
  year={2026}
}

\end{document}